\documentclass[11pt, a4paper]{lumia}

\usepackage[sort&compress]{natbib}
\usepackage{subcaption}
\usepackage{wrapfig}
\usepackage{mathtools}
\usepackage{xurl}
\usepackage{listings}
\usepackage{placeins}
\usepackage{multirow}
\usepackage{makecell}
\usepackage{algorithm}
\usepackage{algorithmic}

\definecolor{modelbaselinerow}{RGB}{246,250,253}
\definecolor{backendvariantrow}{RGB}{238,245,252}
\definecolor{harnessbaselinerow}{RGB}{228,238,250}
\definecolor{oursrow}{RGB}{235,230,248}
\newcommand{\resultgapcolorname}{white}
\newcommand{\resultgap}{\begingroup\setlength{\fboxsep}{0pt}\smash{\colorbox{\resultgapcolorname}{\strut\hspace{6pt}}}\endgroup}
\newcommand{\setresultgapcolor}[1]{\noalign{\gdef\resultgapcolorname{#1}}}

\newcommand{\ourmethod}{MiniDots}
\newcommand{\methodname}{\ourmethod}
\newcommand{\agentmain}{\mathbf{a}_0}
\newcommand{\agentmem}{\mathbf{a}_m}
\newcommand{\agentinv}{\mathbf{a}_i}
\newcommand{\agentskl}{\mathbf{a}_s}
\newcommand{\agentwrk}{\mathbf{a}_w}

\usepackage[capitalize,noabbrev]{cleveref}

\theoremstyle{plain}

\theoremstyle{definition}

\theoremstyle{remark}

\AtBeginDocument{\setlength{\abovedisplayskip}{7pt plus 2pt minus 2pt}\setlength{\belowdisplayskip}{7pt plus 2pt minus 2pt}\setlength{\abovedisplayshortskip}{4pt plus 2pt minus 1pt}\setlength{\belowdisplayshortskip}{4pt plus 2pt minus 1pt}}

\title{\texorpdfstring{\raisebox{-0.18em}[0.78em][0.15em]{\includegraphics[height=1.2em]{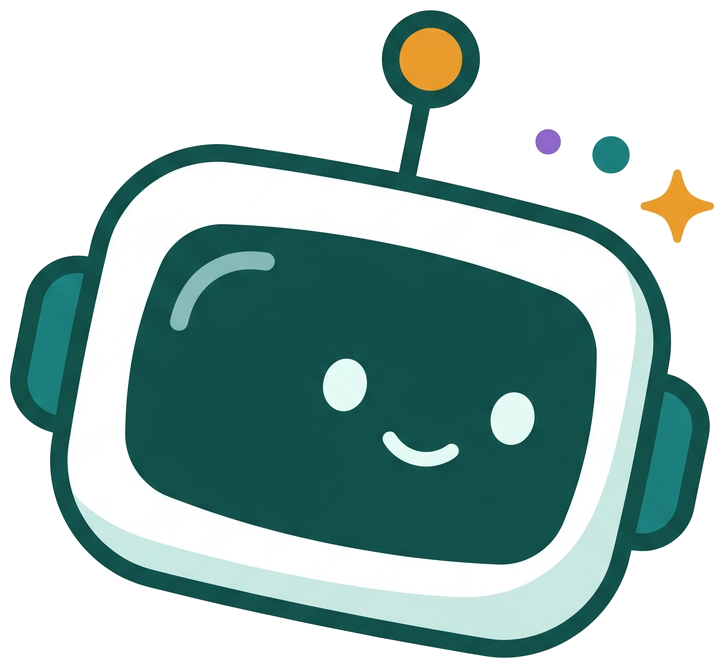}}\hspace{0.24em}}{}MiniDots: A Minimalist Harness for Proactive and Personal Agents}
\setheadertitle{MiniDots: A Minimalist Harness for Proactive and Personal Agents}

\author{Fangzhou Xie$^{1,*}$, Ziyang Zhou$^{2,*}$, Kun Wang$^{2}$, Moayad Aloqaily$^{3}$, Safa Otoum$^{4}$, Yan Feng$^{5}$, Hongyan Hao$^{5,\dagger}$, Zhigang Zeng$^{1}$\\{\Affilfont $^1$Huazhong University of Science and Technology, $^2$Nanyang Technological University, $^3$United Arab Emirates University, $^4$Zayed University, $^5$Meituan}\\{\Affilfont $^*$Equal contribution, $^\dagger$Corresponding author \quad \emailicon\ \texttt{xiefangzhou@hust.edu.cn}, \texttt{haohongyan02@meituan.com}}}

\begin{document}

\begin{abstract}
  Personal LLM agents operate in dynamic multi-session workflows where user preferences and needs evolve and agents must proactively address unstated requirements.
  Existing personal-agent harnesses stack complex modules, yet still conflate storing memory with knowing when it applies and relegate proactivity to external triggers.
  We introduce \ourmethod{}, a minimalist personal-agent harness in which a central orchestrator coordinates four lightweight specialists---Memory, Invoke, Skill, and Working---over a unified personal workspace.
  By integrating persistent user knowledge, reusable skills, and proactive consultation into live execution, \ourmethod{} forms a compact ground--execute--verify--retain loop.
 Instantiated with GLM-5.2, \ourmethod{} outperforms frontier-model baselines and established agent harnesses such as Hermes, OpenClaw, and OneDayAgent across AgentIF-OneDay, $\pi$-Bench, and VitaBench 2.0, delivering substantial gains on proactive personal assistance---+11.0 points on AgentIF-OneDay's Latent Instruction Inference, +5.8/+5.3 (proactivity/completeness) on $\pi$-Bench and +5.4 on VitaBench~2.0 over the strongest same-backbone baselines---while lying on the performance-efficiency Pareto frontier.
  The code is available at \url{https://github.com/123xfz/minidots}.
\end{abstract}

\maketitle

\section{Introduction}
\label{sec:introduction}

\begin{wrapfigure}{r}{0.52\linewidth}
  \vspace{-0.8em}
  \centering
  \includegraphics[width=\linewidth,trim=4bp 3bp 2bp 4bp,clip]{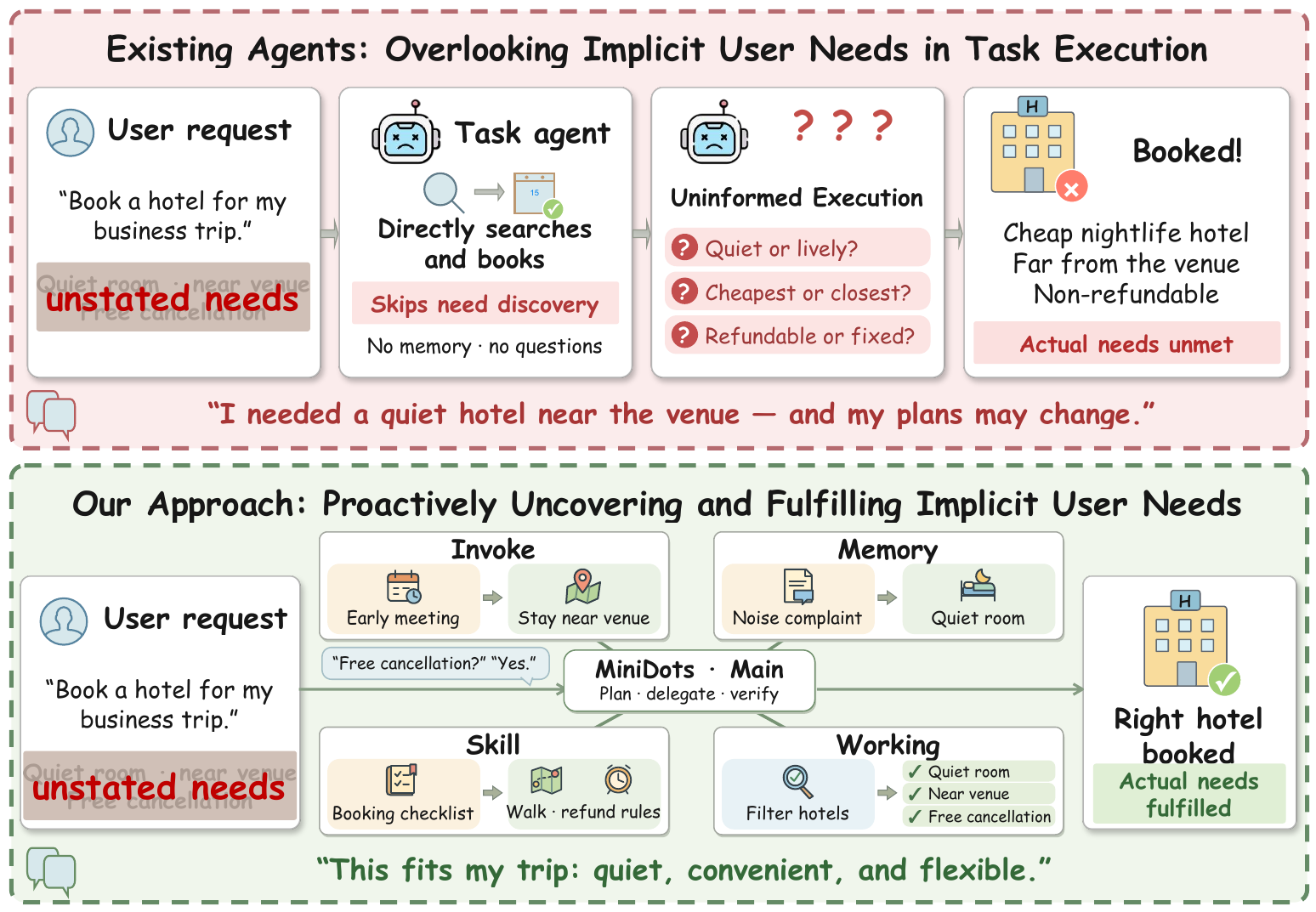}
  \caption{\textbf{Proactive task execution in user-centered scenarios.} A general-purpose agent executes the initial request without clarifying implicit requirements, yielding an outcome that misses key preferences. In contrast, \ourmethod{} proactively surfaces relevant user preferences and prior facts before acting, completing the task in line with the user's intent.}
  \label{fig:implicit-user-needs}
  \vspace{-0.8em}
\end{wrapfigure}

Large language model (LLM) agents are rapidly evolving from stateless chat interfaces into persistent personal agents that handle everyday digital workflows, from travel booking and scheduling to document drafting and routine purchasing~\citep{openai2025chatgptagent,manus2026agent}.
Unlike single-session assistants that reset after each turn, a personal agent compounds value longitudinally by adapting to an individual's evolving habits, commitments, and constraints over extended use.
This momentum has spurred mature commercial systems, including OpenAI Dots~\citep{openai2026dot}, Meta Muse~\citep{meta2026muse}, Claude Duet, and Ant Group's LingGuang, alongside open-source personal harnesses~\citep{openclaw2026agent,nous2026hermes,zai2026autoclaw}.

Despite this rapid adoption, contemporary personal-agent harnesses have grown increasingly complex, layering ever more engineering modules without a clear architectural boundary.
To cut through this complexity, we return to a definitional question: \emph{what fundamentally separates a personal agent from a coding or workplace harness?}
Coding and coworker harnesses~\citep{anthropic2026claudecode,openai2026codex,jaye2026corpgen,zheng2026onedayagent,ma2026longhorizonharness} execute tasks whose acceptance criteria are largely self-contained and externally verifiable, such as passing unit tests or completing a fixed enterprise workflow.
A personal agent, by contrast, operates in an inherently underspecified, individual-centric setting governed by two defining requirements: \emph{personalization} and \emph{proactivity}.
Personalization matters because correctness is defined by a partially observed, evolving user profile rather than a universal rubric.
Proactivity matters because daily requests are naturally brief (e.g., ``book a hotel for my business trip'' in Figure~\ref{fig:implicit-user-needs}): an agent cannot blindly execute the literal prompt, but must actively surface relevant prior constraints, resolve missing requirements, and verify consequential choices before committing.

Existing paradigms pursue these two requirements by stacking increasingly elaborate harness components, yet complexity alone fails to meet real-time, dynamically shifting personal demands.
On personalization, structured memory stores and learned memory managers~\citep{chhikara2025mem0,yan2026memoryr1,yu2026agemem} still mistake \emph{storing a record} for \emph{knowing when it applies}: a one-time past choice is easily promoted into a standing rule, stale defaults override current exceptions~\citep{li2026horizonbench}, and personal tastes become entangled with general task procedures.
On proactivity, background monitors, scheduled briefs, and pre-request triggers~\citep{hu2026proact,zeng2026memoproagent,xu2026promemagent,ma2026commpolicy} treat proactivity as external notification rather than in-task reasoning, leaving execution itself reactive once an underspecified request arrives (Figure~\ref{fig:implicit-user-needs}).
In both cases, bolting heavier infrastructure onto the harness increases latency and fragility while leaving the core execution loop blind to live user intent.
We argue that reliable personal assistance calls instead for a minimalist framework that delivers personalization and proactivity from a small set of clean, tightly coupled primitives.\looseness=-1

To this end, we introduce \ourmethod{}, a minimalist personal-agent harness in which an orchestrator ($\agentmain$) coordinates four lightweight specialists, namely memory ($\agentmem$), invoke ($\agentinv$), skill ($\agentskl$), and working ($\agentwrk$), over a unified workspace $\mathbf{W}_t = (\mathbf{M}_t, \mathbf{S}_t, \mathbf{C}_t)$.
To address personalization without brittle storage pipelines, $\agentmem$ maintains editable, source- and scope-grounded user records ($\mathbf{M}_t$) separately from transient task context ($\mathbf{C}_t$) and evidence-reviewed procedures distilled by $\agentskl$ ($\mathbf{S}_t$), keeping one-off choices distinct from standing preferences and workflows untangled from personal taste.
To make proactivity native to execution, $\agentinv$ draws on long-term user memory ($\mathbf{M}_t$) and procedural memory ($\mathbf{S}_t$) to provide read-only, evidence-based consultation that surfaces implicit constraints, identifies missing requirements, and checks candidate actions before commitment, while $\agentwrk$ carries out bounded subtasks through selective, constraint-preserving handoffs.
Free of elaborate graph backends or background trigger pipelines, these primitives form a compact ground--execute--verify--retain loop that satisfies the core demands of a personal-agent harness through structural simplicity.

Our contributions can be summarized as follows:
\begin{itemize}[leftmargin=1.2em,itemsep=2pt,parsep=0pt,topsep=2pt]
  \item \textbf{Minimalist Framework.} We propose \ourmethod{}, a minimalist personal-agent harness that coordinates four lightweight specialists ($\agentmem$, $\agentinv$, $\agentskl$, and $\agentwrk$) under $\agentmain$ over a unified workspace $\mathbf{W}_t = (\mathbf{M}_t, \mathbf{S}_t, \mathbf{C}_t)$, realizing personalization and proactivity natively without architectural sprawl.
  \item \textbf{Scoped Personalization and In-Loop Proactivity.} We separate source- and scope-grounded user memory from evidence-reviewed procedural skills while embedding read-only proactive consultation and constraint-preserving delegation directly into live execution.
  \item \textbf{Empirical Validation.} Evaluations on AgentIF-OneDay~\citep{chen2026agentifoneday}, $\pi$-Bench~\citep{zhang2026pibench}, and VitaBench~2.0~\citep{chen2026vitabench2} show that \ourmethod{} outperforms frontier models and agent harnesses, improving proactivity by 5.8 points and completeness by 5.3 points on $\pi$-Bench over the strongest same-backbone baselines, and surpassing the official same-backbone personal agent framework and the strongest general-purpose harness on VitaBench~2.0 by 5.4 and 16.9 points, respectively, positioning \ourmethod{} on the performance-efficiency Pareto frontier.
\end{itemize}

\section{Related Work}
\label{sec:related-work}

\paragraph*{Agentic Memory.}
Agentic memory organizes past interactions into persistent, retrievable knowledge for future reasoning and action~\citep{packer2023memgpt,zhong2023memorybank}, with advances in structured memory stores~\citep{chhikara2025mem0,rasmussen2025zep,xu2025amem,zhang2025gmemory} and learned memory management policies~\citep{yan2026memoryr1,yu2026agemem}. Computation-coupled memory evolves editable contexts or generates task-conditioned latent representations~\citep{zhang2025ace,zhang2025memgen,shao2026clm}. Procedural memory distills successful trajectories into reusable workflows and skills~\citep{wang2023voyager,wang2024awm,zheng2025skillweaver,zhou2026eviskill,tang2026wikiskill}.
While effective at storing and retrieving past interactions, such methods often conflate recording information with knowing when it applies, risking stale defaults and personal preferences entangled with general workflows.

\paragraph*{Agent Harness.}
Agent harnesses support extended workflows through explicit planning~\citep{erdogan2025planandact}, persistent task state and execution memory~\citep{jaye2026corpgen,zheng2026onedayagent,ma2026longhorizonharness}, multi-agent coordination with delegation and specialized roles~\citep{hong2023metagpt,wu2023autogen,fourney2024magenticone}, and structured interaction with software environments~\citep{wang2024openhands,yang2024sweagent}. Integrated agent harnesses further consolidate these capabilities alongside broad tool access, context management, and reusable skills~\citep{anthropic2026claudecode,nous2026hermes,openai2026codex}. However, these harnesses primarily target self-contained, externally verifiable workflows or stack heavy engineering modules, leaving the core execution loop largely blind to evolving user preferences and implicit task constraints.

\paragraph*{Proactive Personal Agents.}
Proactive personal agents infer user needs and initiate timely assistance from interaction histories and state context~\citep{lu2024proactiveagent,yang2025contextagent,hu2026proact,zeng2026memoproagent,xu2026promemagent}. Personalized agents use persistent profiles, preference elicitation, uncertainty-aware clarification, human feedback, and adaptive communication policies~\citep{westhausser2025profiles,suri2025clarification,montazeralghaem2025clarifying,liang2026pahf,ma2026commpolicy}. More recently, commercial agents combine long-term memory and proactive personalized planning~\citep{openai2026dot,meta2026muse}.
However, existing designs largely treat proactivity as external triggers or pre-request notifications, leaving how to unify scoped personalization with in-loop proactivity largely underexplored.
To address these gaps, we introduce \ourmethod{}, a minimalist personal-agent harness that coordinates four lightweight specialists over a unified workspace, integrating scope-grounded memory, reusable skills, and read-only proactive consultation into live execution.

\section{Methodology}
\label{sec:methods}

\begin{figure}[!t]
  \centering
  \includegraphics[width=\textwidth]{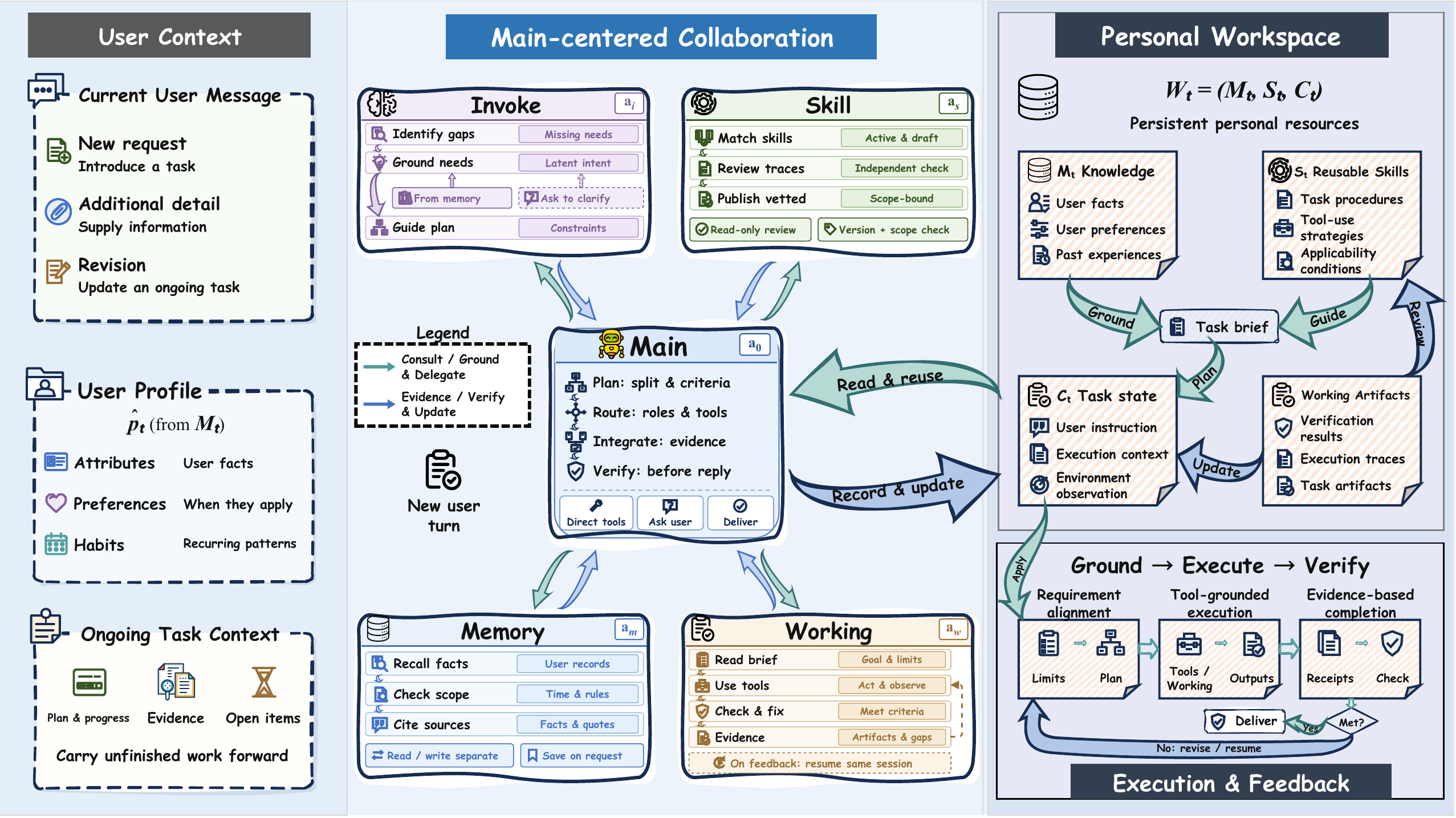}
  \caption{Overview of \ourmethod{}. Left: task goals, inputs, and constraints
  are grounded in the user's preferences, history, and background. Center:
  $\agentmain$ coordinates $\agentinv$, $\agentmem$, $\agentskl$, and $\agentwrk$ through consultations,
  delegated subtasks, and returned evidence. Right: the Personal Workspace
  maintains personal knowledge, reusable skills, execution evidence, and task
  state, supporting a grounding--execution--verification--retain loop.}
  \label{fig:minidots-overview}
  \vspace{-1.0em}
\end{figure}

Our central idea is to embed personalization and proactivity directly into the execution loop through a small set of tightly coordinated specialists operating over a unified workspace. Figure~\ref{fig:minidots-overview} provides an overview of \ourmethod{}. Section~\ref{sec:preliminary} introduces the streaming personal-assistance setting and the unified file-native workspace. Section~\ref{sec:hierarchical-coordination} describes how $\agentmain$ orchestrates four specialized subagents over this workspace. Section~\ref{sec:task-workflow} presents the overall workflow.

\subsection{Preliminary}
\label{sec:preliminary}

\paragraph*{Task setting and interaction loop.}
A task may span several interactions, each pairing a user message $x_t$ with a reply $y_t$.
We denote by $p_t^\star$ the user's true profile, encompassing the full set of personal attributes, background facts, habits, and context-dependent preferences relevant to personal assistance.
This profile evolves over time and is only partially observable to the agent.
The agent builds and revises its estimate $\hat p_t$ of $p_t^\star$ using past interactions, known facts, and user corrections stored in memory $\mathbf{M}_t$.

\ourmethod{} maintains a persistent, file-native workspace $\mathbf{W}_t=(\mathbf{M}_t,\mathbf{S}_t,\mathbf{C}_t)$.
Procedural skills $\mathbf{S}_t$ capture reusable workflows, while task context $\mathbf{C}_t$ tracks temporary constraints and unfinished work.
Given the dialogue history $\mathbf{H}_t$, available tools $\mathcal{T}_t$, and an initial environment observation $o_t$, the turn interaction $\mathcal{I}_\pi$ proceeds under orchestration policy $\pi$:
\begin{equation}
\begin{aligned}
(y_t,\tau_t)
  &=\mathcal{I}_{\pi}(x_t,\mathbf{H}_t,\mathbf{W}_t,\mathcal{T}_t,o_t),\\
(\mathbf{M}_{t+1},\mathbf{C}_{t+1})&=\mu(\mathbf{M}_t,\mathbf{C}_t,\tau_t),\\
\mathbf{S}_{t+1}&=\sigma(\mathbf{S}_t,\tau_t).
\end{aligned}
\label{eq:streaming-personal-loop}
\end{equation}
Here, $\tau_t$ records actions, observations, and generated artifacts; separate update rules $\mu$ and $\sigma$ let user knowledge and reusable procedures evolve under distinct evidence requirements.\looseness=-1

\paragraph*{Decision-specific requirements.}
At decision $k$, the agent uses $\hat p_t$ and $\mathbf{C}_{t,k}$ to infer active requirements:
\begin{equation}
\mathcal R_{t,k}
= \mathcal R_t^{\mathrm{exp}} \cup \widehat{\mathcal R}_{t,k}^{\mathrm{imp}},
\label{eq:applicable-requirements}
\end{equation}
where $\mathcal R_t^{\mathrm{exp}}$ contains the user's explicit requirements.
The agent includes an implicit requirement in $\widehat{\mathcal R}_{t,k}^{\mathrm{imp}}$ only when evidence supports its applicability to the current decision and it is consistent with explicit instructions.
Unresolved questions remain in $\mathcal U_{t,k}$.
\emph{Personalization} involves modeling the user and applying relevant knowledge, while \emph{proactivity} identifies unstated needs, seeks missing evidence, and revises proposed actions accordingly.

\subsection{Agent Orchestration for Personalized Assistance}
\label{sec:hierarchical-coordination}

\ourmethod{} organizes personalized assistance around two complementary processes: maintaining personal and procedural knowledge, and proactively applying that knowledge during task execution.
A central orchestrator, Main ($\agentmain$), coordinates four specialists over the shared workspace.
Memory ($\agentmem$) maintains the evidence underlying the estimated user profile $\hat p_t$, while Skill ($\agentskl$) distills reusable procedures from execution experience.
Invoke ($\agentinv$) independently reviews plans, actions, and outcomes for overlooked requirements, while Working ($\agentwrk$) executes delegated subtasks under the applicable constraints.\looseness=-1

\paragraph*{Main Orchestrator ($\agentmain$).}
Main retains final decision authority, resolving specialist recommendations and integrating execution results.
At decision $k$, the task context $\mathbf{C}_{t,k}$ records the current plan, evidence, applicable requirements $\mathcal R_{t,k}$, and unresolved questions $\mathcal U_{t,k}$.
Given $x_t$ and $\mathbf{C}_{t,k}$, Main selects an operation $r_{t,k}$ and a request $q_{t,k}$:
\begin{equation}
\begin{aligned}
(r_{t,k},q_{t,k})
 &\sim\pi(\cdot\mid x_t,\mathbf{C}_{t,k}),\\
(d_{t,k},\widetilde{\mathbf{W}}_{t,k})
 &=\mathbf{\Phi}_{r_{t,k}}(q_{t,k};\mathbf{W}_{t,k},\mathcal T_t),\\
\mathbf{W}_{t,k+1}
 &=\operatorname{Integrate}
   (\widetilde{\mathbf{W}}_{t,k},q_{t,k},d_{t,k}).
\end{aligned}
\label{eq:hierarchical-coordination}
\end{equation}
The operation $\mathbf{\Phi}_{r_{t,k}}$ calls a specialist, invokes a tool, or interacts with the user, returning a result $d_{t,k}$ and the resulting workspace $\widetilde{\mathbf{W}}_{t,k}$.
Read-only operations leave the workspace unchanged.
Main integrates the result into the task context for subsequent decisions.
Appendix~\ref{app:delegation-schema} details the specialist interfaces.\looseness=-1

\paragraph*{Memory Subagent ($\agentmem$).}
\ourmethod{} stores user knowledge as editable files, allowing Memory to directly inspect and revise individual records while preserving their sources, applicability conditions, and correction histories.
At Main's request, Memory reconciles new evidence $\Delta_{t,k}$ with existing records through the memory component $\mu_M$ of $\mu$:
\begin{equation}
\mathbf{M}_{t,k+1}
=\mu_M(\mathbf{M}_{t,k},\Delta_{t,k}).
\label{eq:memory-maintenance}
\end{equation}

Memory evaluates evidence along two dimensions: its \emph{source} (how the evidence was obtained) and its \emph{scope} (when and under what conditions it applies).
Explicit user instructions take precedence over conflicting historical defaults.
Temporary exceptions remain in $\mathbf{C}_t$, while lasting corrections revise the corresponding records in $\mathbf{M}_t$.
For example, a past first-class booking alone establishes no standing preference.
Given a first-class default for business travel, ``second class this time'' overrides it for one trip, whereas ``second class from now on'' revises it.

Given a query $q^m_{t,k}$, Memory checks retrieved records against their scope and subsequent corrections.
It returns supporting evidence $\mathcal D_{t,k}$ together with its sources and the conditions under which it applies.

\paragraph*{Invoke Subagent ($\agentinv$).}
Main consults Invoke on demand when user-specific information could affect a decision.
To avoid being implicitly influenced by Main's prior assumptions, Invoke independently reviews a candidate plan, tool call, or execution result $v_{t,k}$ in a separate, read-only context.
It identifies potentially overlooked requirements and examines what information could change the current decision, consulting Memory for user-specific evidence $\mathcal D_{t,k}$ and Skill for relevant procedural checks.
Each finding in $\mathcal G_{t,k}$ cites its evidence, identifies the affected decision or output, and recommends an action.
\begin{equation}
\begin{aligned}
\mathcal G_{t,k}
 &=\agentinv
   (x_t,\mathbf{C}_{t,k},v_{t,k},\mathcal D_{t,k}),\\
(\mathcal R_{t,k}^{+},\mathcal U_{t,k}^{+})
 &=\operatorname{Resolve}_{\pi}
   (\mathbf{C}_{t,k},\mathcal G_{t,k}).
\end{aligned}
\label{eq:invoke-grounding}
\end{equation}

Main resolves each finding by adopting supported requirements, rejecting unsupported or inapplicable recommendations, deferring questions that require further evidence, or recording requirements already satisfied.
It revises the plan accordingly and removes settled questions from $\mathcal U_{t,k}^{+}$.
When missing or conflicting evidence could affect the decision, Main first consults available records or tools.
It asks the user if a consequential choice remains unresolved or authorization is missing.

\paragraph*{Skill Subagent ($\agentskl$).}
Skill distills reusable procedures and verification checks from successful actions, error recovery, and user corrections.
It searches $\mathbf{S}_t$ before drafting a new procedure or revising an existing one.
Each candidate specifies its applicability conditions, execution steps, and verification checks.\looseness=-1

Given execution evidence $\mathcal E_t=(\tau_t,\mathcal O_t,\mathcal A_t,\mathcal F_t)$, comprising the trajectory, original tool outputs, task artifacts, and user feedback, Skill drafts a candidate $c_0$ via $\operatorname{Draft}_\psi$ and optionally revises it via $\operatorname{Revise}_\psi$ following independent review $\mathcal V_\omega$:
\begin{equation}
\begin{aligned}
c_0&=\operatorname{Draft}_\psi(\mathcal E_t,\mathbf{S}_t),\\
c_1&=\operatorname{Revise}_\psi\bigl(c_0,\mathcal V_\omega(c_0;\mathcal E_t)\bigr),
\end{aligned}
\label{eq:skill-distillation}
\end{equation}
where $\psi$ denotes the Skill policy, and the same backbone serves as reviewer $\mathcal V_\omega$ in a separate, read-only context.
It checks whether the evidence supports the proposed scope, steps, and verification criteria, and flags personal preferences encoded as general rules.
Skill can revise and resubmit a candidate once per task.
Under $\sigma$, it publishes procedures only within their supported scope and retains candidates with open evidence gaps in $\mathbf{S}_{t+1}$.\looseness=-1

For example, after a milk tea order failed because the selected drink contained fixed toppings, Skill extracted a check for conflicts between product ingredients and user constraints.
The user's preference for no toppings remains in Memory.

Given a query $q^s_{t,k}$, Skill retrieves relevant procedures with their applicability conditions and review status.
Main can apply published procedures under matching conditions and verify tentative guidance against current evidence.
Invoke can use these checks to identify potential omissions before execution.

\paragraph*{Working Subagent ($\agentwrk$).}
For each subtask $j$, Main selects the relevant requirement subset $\Pi_j(\mathcal R_{t,k})$ and translates it into completion checks $\mathbf{V}_j$.
Together with the goal $g_j$, inputs $\mathbf{I}_j$, and optional skill guidance $s_j$, these form the delegation request $b_j$:
\begin{equation}
\begin{aligned}
b_j &= \langle g_j,\mathbf{I}_j,\Pi_j(\mathcal R_{t,k}),s_j,\mathbf{V}_j\rangle,\\
(d_j,h_j^+) &= \agentwrk(h_j,b_j;\mathcal T_t).
\end{aligned}
\label{eq:personalized-handoff}
\end{equation}

Working executes the subtask in a separate session with history $h_j$, returning the updated history $h_j^+$ and a report $d_j$ containing execution evidence, verification results, and unresolved issues.
Main checks this evidence against $\mathbf{V}_j$ before integrating the result.
If a check fails or requirements change, Main can resume the same session and instruct Working to revise the output and repeat the affected checks.\looseness=-1

\subsection{Operational Dynamics of Personalized Assistance}
\label{sec:task-workflow}

\Needspace{15\baselineskip}
\begin{wrapfigure}[15]{r}{0.48\linewidth}
\vspace{-2.0em}
\begin{minipage}{\linewidth}
\begin{algorithm}[H]
\caption{Personalized task execution}
\label{alg:personal-loop}
\footnotesize
\linespread{0.80}\selectfont
\begin{algorithmic}[1]
\item[] \textbf{Input} $x_t,\mathbf H_t,\mathbf W_t,\mathcal T_t,o_t$
\STATE Initialize $\mathbf C_{t,0}$ and the execution trace $\tau_t$
\STATE $k \gets 0$
\WHILE{work remains and progress is possible}
  \STATE Collect available results from $\agentwrk$
  \STATE Update $\mathcal R_{t,k}$ and $\mathcal U_{t,k}$ in $\mathbf C_{t,k}$
  \STATE $(r_{t,k},q_{t,k}) \sim \pi(\cdot\mid x_t,\mathbf C_{t,k})$
  \IF{$r_{t,k}=\agentinv$}
    \STATE Review the target and resolve findings
  \ELSIF{$r_{t,k}=\agentwrk$}
    \STATE Dispatch or resume work with $\Pi_j(\mathcal R_{t,k})$
  \ELSE
    \STATE Query $\agentmem$ or $\agentskl$, use a tool, or ask the user
  \ENDIF
  \STATE Integrate evidence into $\mathbf W_{t,k+1}$ and update $\tau_t$
  \STATE Verify results and reopen unmet requirements
  \STATE $k \gets k+1$
\ENDWHILE
\STATE Update $\mathbf W_{t+1}$ via Eq.~\eqref{eq:streaming-personal-loop}
\STATE \textbf{return} verified results and unresolved issues
\end{algorithmic}
\end{algorithm}
\end{minipage}
\vspace{-0.2em}
\end{wrapfigure}

Algorithm~\ref{alg:personal-loop} operationalizes the four specialists as a unified \emph{ground--execute--verify--retain} loop over the personal workspace.
In \ourmethod{}, personalization unfolds iteratively alongside execution as new observations and user constraints emerge.
At each step $k$, Main first collects available reports from concurrent $\agentwrk$ sessions and refreshes the applicable requirements $\mathcal{R}_{t,k}$ and unresolved questions $\mathcal{U}_{t,k}$ in $\mathbf{C}_{t,k}$, then selects the next operation $(r_{t,k},q_{t,k}) \sim \pi(\cdot \mid x_t,\mathbf{C}_{t,k})$.

For well-specified requests, Main executes directly with minimal overhead; when a candidate plan, tool call, or deliverable may depend on implicit preferences or prior corrections, Main consults $\agentinv$ in a read-only context to ground its decision and incorporates the resolved findings into $\mathbf{C}_{t,k}$, or queries $\agentmem$, $\agentskl$, and external tools as needed.
Bounded subtasks are delegated concurrently to $\agentwrk$ with the relevant requirement subset $\Pi_j(\mathcal{R}_{t,k})$ and completion checks $\mathbf{V}_j$.
Returned evidence and artifacts are integrated into $\mathbf{W}_{t,k+1}$ and $\tau_t$ and verified against the updated $\mathcal{R}_{t,k}$; whenever a check fails or newly surfaced evidence alters an earlier decision, Main reopens the affected subtask by resuming $\agentwrk$'s session $h_j$.\looseness=-1

The loop terminates once all applicable requirements are verified or further progress requires external input, returning verified deliverables alongside any remaining items in $\mathcal{U}_{t,k}$.
Finally, separating within-turn integration ($\mathbf{W}_{t,k+1}$) from end-of-turn retention ($\mathbf{W}_{t+1}$) confines transient exceptions and intermediate revisions to $\mathbf{C}_{t,k}$, ensuring that durable preference updates and evidence-reviewed procedures are committed from the verified trace $\tau_t$ via Eq.~\eqref{eq:streaming-personal-loop}.

\Needspace{8\baselineskip}
\section{Experiments}
\label{sec:experiments}

\begin{table}[!t]
  \centering
  \captionsetup{font=footnotesize,aboveskip=0pt,belowskip=2pt}
  \caption{AgentIF-OneDay scores ($\uparrow$): Open Workflow Execution (OWE), Latent Instruction Inference (LII), and Iterative Refinement (IR); bold marks column best. $^\dagger$ denotes official release results~\citep{chen2026agentifoneday} (Gemini-3-Pro-Preview judge); $^\ddagger$ denotes results from~\citet{zheng2026onedayagent} and unmarked rows are newly evaluated, both using Gemini-3.1-Pro-Preview (Appendix~\ref{sec:baseline-details}).}
  \label{tab:agentif-oneday}
  \fontsize{7}{7.6}\selectfont
  \renewcommand{\arraystretch}{0.82}
  \setlength{\tabcolsep}{2.5pt}
  \setlength{\aboverulesep}{0.7pt}
  \setlength{\belowrulesep}{0.7pt}

  \gdef\resultgapcolorname{white}
  \begin{tabularx}{\textwidth}{@{}l*{11}{>{\centering\arraybackslash}X}@{\resultgap}>{\centering\arraybackslash}X@{}}
      \setresultgapcolor{white}
      \toprule

      \textbf{Metric [0,1]}
      & \multicolumn{3}{c}{\textit{Task Type}}
      & \multicolumn{3}{c}{\textit{Domain}}
      & \multicolumn{3}{c}{\textit{Rubric}}
      & \multicolumn{2}{c}{\textit{Input Attachment}}
      & \multicolumn{1}{c}{\textit{Overall}} \\

      \cmidrule(lr){2-4}
      \cmidrule(lr){5-7}
      \cmidrule(lr){8-10}
      \cmidrule(lr){11-12}
      \cmidrule(lr){13-13}

      \textbf{Methods / Backends}
      & OWE & LII & IR
      & Work & Life & Study
      & Inst. & Fact. & Logic
      & w/o & w/
      & \textbf{Score} \\

      \midrule
      \multicolumn{13}{l}{\textit{Off-the-shelf Agents}} \\
      \addlinespace[0pt]

      \setresultgapcolor{modelbaselinerow}
      \rowcolor{modelbaselinerow}
      MiniMax-Agent$^\dagger$
      & 0.525 & 0.510 & 0.717
      & -- & -- & --
      & 0.709 & 0.623 & 0.755
      & 0.502 & 0.603
      & 0.562 \\

      \rowcolor{modelbaselinerow}
      ChatGPT-Agent$^\dagger$
      & 0.606 & 0.613 & 0.689
      & 0.722 & 0.697 & 0.593
      & 0.739 & 0.687 & 0.673
      & 0.566 & 0.666
      & 0.626 \\

      \rowcolor{modelbaselinerow}
      Genspark$^\dagger$
      & 0.577 & 0.719 & 0.681
      & 0.719 & 0.679 & 0.712
      & 0.766 & 0.663 & 0.720
      & 0.551 & 0.691
      & 0.635 \\

      \rowcolor{modelbaselinerow}
      Manus$^\dagger$
      & 0.661 & 0.610 & 0.646
      & 0.703 & 0.734 & 0.644
      & 0.762 & 0.731 & 0.693
      & 0.644 & 0.646
      & 0.645 \\

      \rowcolor{modelbaselinerow}
      Codex(GPT-5.5 medium)$^\ddagger$
      & 0.682 & 0.648 & 0.638
      & 0.740 & 0.584 & 0.529
      & 0.651 & 0.672 & 0.665
      & 0.613 & 0.699
      & 0.664 \\

      \rowcolor{modelbaselinerow}
      AutoClaw$^\dagger$
      & -- & -- & --
      & -- & -- & --
      & -- & -- & --
      & -- & --
      & 0.799 \\

      \midrule
      \multicolumn{13}{l}{\textit{Harness-based Agents}} \\
      \addlinespace[0pt]

      \setresultgapcolor{harnessbaselinerow}
      \rowcolor{harnessbaselinerow}
      Qwen3.6-27B + OneDayAgent$^\ddagger$
      & 0.606 & 0.649 & 0.589
      & 0.628 & 0.725 & 0.491
      & 0.543 & 0.617 & 0.769
      & 0.611 & 0.615
      & 0.613 \\

      \rowcolor{harnessbaselinerow}
      Qwen3.5-9B + OneDayAgent$^\ddagger$
      & 0.654 & 0.608 & 0.565
      & 0.674 & 0.615 & 0.500
      & 0.607 & 0.611 & 0.724
      & 0.625 & 0.623
      & 0.624 \\

      \rowcolor{harnessbaselinerow}
      GLM-5.2 + DeepSeek Harness
      & 0.647 & 0.655 & 0.739
      & 0.698 & 0.667 & 0.590
      & 0.617 & 0.680 & 0.741
      & 0.652 & 0.679
      & 0.668 \\

      \rowcolor{harnessbaselinerow}
      Qwen3.5-397B-A17B + OneDayAgent$^\ddagger$
      & 0.763 & 0.623 & 0.666
      & 0.728 & 0.682 & 0.674
      & 0.671 & 0.718 & 0.750
      & 0.722 & 0.698
      & 0.708 \\

      \rowcolor{harnessbaselinerow}
      GLM-5.2 + OpenClaw
      & 0.706 & 0.687 & 0.750
      & 0.739 & 0.773 & 0.590
      & 0.690 & 0.704 & 0.792
      & 0.684 & 0.729
      & 0.711 \\

      \rowcolor{harnessbaselinerow}
      GLM-5.2 + Hermes
      & 0.743 & 0.680 & 0.716
      & 0.767 & 0.801 & 0.544
      & 0.710 & 0.691 & 0.887
      & 0.721 & 0.722
      & 0.722 \\

      \rowcolor{harnessbaselinerow}
      Gemini-3.1-Pro-Preview + OneDayAgent$^\ddagger$
      & 0.714 & 0.806 & 0.743
      & 0.774 & 0.730 & 0.674
      & 0.783 & 0.714 & 0.776
      & 0.651 & 0.806
      & 0.743 \\

      \rowcolor{harnessbaselinerow}
      GLM-5.2 + OneDayAgent$^\ddagger$
      & 0.818 & 0.821 & 0.829
      & 0.855 & 0.823 & 0.731
      & 0.784 & 0.835 & 0.846
      & 0.782 & 0.847
      & 0.821 \\

      \midrule
      \multicolumn{13}{l}{\textit{Ours}} \\
      \addlinespace[0pt]
      \setresultgapcolor{oursrow}
      \rowcolor{oursrow}
      GLM-5.2 + \ourmethod{}
      & \textbf{0.848} & \textbf{0.931} & \textbf{0.881}
      & \textbf{0.898} & \textbf{0.880} & \textbf{0.816}
      & \textbf{0.849} & \textbf{0.880} & \textbf{0.921}
      & \textbf{0.879} & \textbf{0.873}
      & \textbf{0.876} \\

      \bottomrule
  \end{tabularx}
  \vspace{-15pt}
\end{table}

\subsection{Experimental Setup}
\label{sec:experimental-settings}

\paragraph{Benchmarks.}
We evaluate \methodname{} on AgentIF-OneDay~\citep{chen2026agentifoneday}, which measures everyday task execution; $\pi$-Bench~\citep{zhang2026pibench}, which evaluates proactive requirement alignment; and VitaBench~2.0~\citep{chen2026vitabench2}, which evaluates long-term personalization. Detailed descriptions and dataset statistics are provided in Appendix~\ref{sec:benchmark-details}.

\paragraph{Backbone Models.}
We instantiate \methodname{} with GLM-5.2~\citep{glm2026glm5} as the default backbone and additionally evaluate Seed2.0-Pro~\citep{bytedance2026seed2} on $\pi$-Bench. Main and its specialist agents use the same backbone model. Appendix~\ref{sec:evaluation-protocol} describes the evaluation protocol. Appendix~\ref{app:delegation-schema} describes the decision procedure and provides implementation details.

\paragraph{Baselines.}
We compare \ourmethod{} against three groups of baselines.
\textbf{Official-framework baselines} cover a diverse set of
proprietary and open-weight LLMs.
Unless otherwise specified, standalone model names denote
results obtained with the official agent scaffold on
$\pi$-Bench~\citep{zhang2026pibench} or the official Agentic Memory framework on
VitaBench~2.0~\citep{chen2026vitabench2}; published baseline results are cited directly from the respective official papers (marked with $^\dagger$ in Table~\ref{tab:pi-bench}), while GLM-5.2 under each official framework is evaluated by us under the same protocol.
\textbf{Off-the-shelf agents} on AgentIF-OneDay include
MiniMax-Agent~\citep{minimax2025agent},
ChatGPT-Agent~\citep{openai2025chatgptagent},
Genspark~\citep{genspark2026agent},
Manus~\citep{manus2026agent},
Codex~\citep{openai2026codex},
and AutoClaw~\citep{zai2026autoclaw}.
\textbf{Agent harnesses} include
OneDayAgent~\citep{zheng2026onedayagent},
DeepSeek Harness~\citep{deepseek2026harness},
OpenClaw~\citep{openclaw2026agent},
and Hermes~\citep{nous2026hermes}.
To assess harness effects, we compare selected systems using the same backbone under each benchmark's official evaluation protocol.
On AgentIF-OneDay, as the official Gemini-3-Pro-Preview judge is unavailable, we follow~\citet{zheng2026onedayagent} and use Gemini-3.1-Pro-Preview, which scores 3.12 points lower on paired runs~\citep{zheng2026onedayagent} and is thus conservative relative to $^\dagger$ baselines.
Appendices~\ref{sec:baseline-details} and~\ref{sec:evaluation-protocol} detail the baseline configurations.\looseness=-1

\Needspace{4\baselineskip}
\subsection{Main Results}
\label{sec:main-results}\label{sec:harness-effects}

\begin{figure}[!t]
  \vspace{-6pt}
  \centering
  \setlength{\parskip}{0pt}
  \captionsetup{font=small,aboveskip=2pt,belowskip=0pt}
  \begin{subfigure}[t]{\textwidth}
    \centering
    {\small\textbf{(a)}}\par\vspace{-2pt}
    \includegraphics[width=\linewidth,trim=6bp 21bp 1bp 1bp,clip]{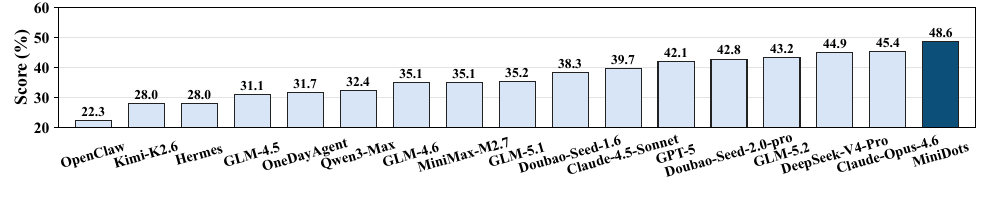}
    \label{fig:vitabench-2-avg}
  \end{subfigure}\par\nointerlineskip
  \vspace{-3pt}
  \begin{subfigure}[t]{\textwidth}
    \centering
    {\small\textbf{(b)}}\par\vspace{-2pt}
    \includegraphics[width=\linewidth,trim=6bp 13bp 1bp 1bp,clip]{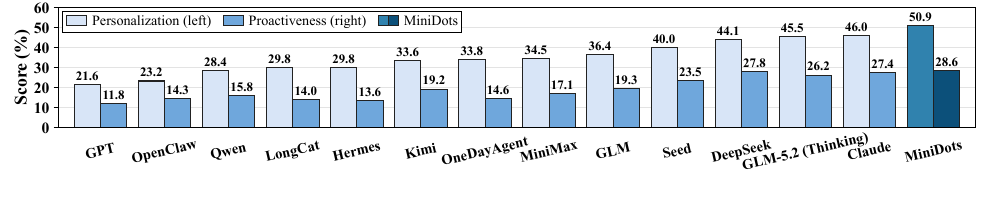}
    \label{fig:vitabench-2-personalization}
  \end{subfigure}
  \vspace{-5pt}
  \caption{VitaBench~2.0 (\%, Avg@4, $\uparrow$). (a) Overall scores (all models use Thinking variants) and (b) Personalization and Proactiveness. Official Agentic Memory baselines other than GLM-5.2 (12 individual models in (a) and 9 model-family averages in (b)) are reported from~\citet{chen2026vitabench2}; GLM-5.2 (Thinking) under Agentic Memory and the four GLM-5.2 (Thinking) harnesses (OpenClaw, Hermes, OneDayAgent, and \ourmethod{}) are evaluated under the same protocol.}
  \label{fig:vitabench-2}
  \vspace{-15pt}
\end{figure}

\textbf{\methodname{} achieves the strongest overall performance across all three benchmarks.}
As shown in Table~\ref{tab:agentif-oneday}, \methodname{} scores 87.6\% on AgentIF-OneDay, surpassing the strongest baseline by 5.5 percentage points and leading across all reported task types, domains, rubric dimensions, and attachment settings.
On $\pi$-Bench (Table~\ref{tab:pi-bench}), it achieves 73.5\% PROC and 71.2\% COMP, exceeding the strongest same-backbone baselines by 5.8 and 5.3 points, and the strongest baselines across all models by 5.8 and 3.6 points, respectively.
On VitaBench~2.0 (Figure~\ref{fig:vitabench-2}), it reaches 48.6\%, surpassing the strongest same-backbone baseline---GLM-5.2 under Agentic Memory---by 5.4 points and outperforming the strongest overall Agentic Memory baseline, Claude Opus 4.6 (Thinking), by 3.2 points.

\begin{table}[!t]
  \centering
  \captionsetup{font=footnotesize,aboveskip=0pt,belowskip=2pt}
  \caption{$\pi$-Bench results (\%, $\uparrow$). The Average columns report means over three runs with standard deviations in subscript. Each persona column lists Proactivity (PROC) / Completeness (COMP). Bold marks the highest score for each metric within each column. $^\dagger$ marks official-scaffold baseline results reported from~\citet{zhang2026pibench}; all unmarked rows (including GLM-5.2 under the official scaffold) are evaluated under the same protocol.}
  \label{tab:pi-bench}
  \fontsize{7}{7.8}\selectfont
  \renewcommand{\arraystretch}{0.86}
  \setlength{\tabcolsep}{3pt}
  \setlength{\aboverulesep}{0.7pt}
  \setlength{\belowrulesep}{0.7pt}
  \begin{tabularx}{\textwidth}{@{}l*{7}{>{\centering\arraybackslash}X}@{}}
    \toprule
    \textbf{Model / Backend}
    & \multicolumn{2}{c}{\textbf{Average}}
    & \multicolumn{5}{c}{\textbf{User domain}} \\
    \cmidrule(lr){2-3}
    \cmidrule(lr){4-8}
    & \textbf{PROC} & \textbf{COMP}
    & \textbf{Researcher} & \textbf{Marketer}
    & \textbf{Pharmacist} & \textbf{Law Trainee}
    & \textbf{Financier} \\
    \midrule
    \multicolumn{8}{l}{\textit{Official-framework baselines}} \\
    \addlinespace[0pt]
    \rowcolor{modelbaselinerow}
    GPT-5.4$^\dagger$
    & $67.0_{2.1}$ & $65.6_{1.8}$
    & 46.0 / 66.4 & 78.2 / 67.1
    & 75.9 / 71.5 & 56.9 / 61.9
    & 78.1 / 61.2 \\
    \rowcolor{modelbaselinerow}
    Gemini 3.1 Pro$^\dagger$
    & $57.1_{0.9}$ & $60.0_{0.8}$
    & 41.1 / 59.2 & 65.0 / 62.1
    & 71.0 / 72.1 & 50.0 / 55.3 & 58.6 / 51.1 \\
    \rowcolor{modelbaselinerow}
    Claude Opus 4.6$^\dagger$
    & $65.5_{1.4}$ & $67.6_{1.5}$
    & \textbf{50.3} / 74.5 & 75.0 / 74.6
    & 82.8 / 68.6 & 45.7 / 57.2 & 73.8 / 63.2 \\
    \rowcolor{modelbaselinerow}
    DeepSeek-V3.2$^\dagger$
    & $53.3_{1.9}$ & $57.8_{3.0}$
    & 29.0 / 66.9 & 69.1 / 59.4
    & 75.9 / 62.6 & 33.2 / 51.1 & 59.1 / 48.9 \\
    \rowcolor{modelbaselinerow}
    MiniMax-M2.7$^\dagger$
    & $55.6_{3.2}$ & $60.0_{1.8}$
    & 33.4 / 63.9 & 71.9 / 61.9
    & 77.1 / 63.6 & 38.6 / 52.5 & 57.2 / 58.1 \\
    \rowcolor{modelbaselinerow}
    Kimi-K2.5$^\dagger$
    & $43.1_{0.2}$ & $61.6_{1.9}$
    & 28.9 / 63.5 & 41.2 / 62.3
    & 70.1 / 74.8 & 34.8 / 54.4 & 40.4 / 52.9 \\
    \rowcolor{modelbaselinerow}
    Seed2.0-Pro$^\dagger$
    & $58.4_{0.9}$ & $52.1_{3.8}$
    & 38.9 / 59.6 & 71.4 / 44.2
    & 77.0 / 67.6 & 46.0 / 44.7 & 58.7 / 44.5 \\
    \rowcolor{modelbaselinerow}
    GLM-5.1$^\dagger$
    & $58.4_{0.8}$ & $63.6_{2.9}$
    & 41.8 / 61.6 & 62.6 / 69.1
    & 75.2 / 70.3 & 45.5 / 57.3 & 66.7 / 59.8 \\
    \rowcolor{modelbaselinerow}
    GLM-5.2
    & $67.7_{1.2}$ & $60.5_{2.5}$
    & 43.0 / 66.3 & 88.4 / 59.9
    & 84.0 / \textbf{75.8} & 45.3 / \textbf{62.2} & 77.8 / 38.2 \\
    \rowcolor{modelbaselinerow}
    Qwen3.6-Plus$^\dagger$
    & $64.0_{1.1}$ & $64.1_{0.6}$
    & 40.1 / 70.0 & 77.5 / 66.6
    & 79.7 / 70.2 & 45.7 / 60.2 & 77.1 / 53.6 \\
    \midrule
    \multicolumn{8}{l}{\textit{Harness baselines}} \\

    \rowcolor{harnessbaselinerow}
    Seed2.0-Pro + Hermes
    & $58.8_{1.2}$ & $58.5_{3.2}$
    & 31.6 / 54.7 & 78.2 / 55.5
    & 78.6 / 72.9 & 36.3 / 51.9 & 69.3 / 57.5 \\
    \rowcolor{harnessbaselinerow}
    GLM-5.2 + OpenClaw
    & $64.6_{1.1}$ & $65.9_{2.4}$
    & 40.6 / \textbf{77.1} & 77.4 / 61.9
    & 81.2 / 75.7 & 45.4 / 57.9 & 78.6 / 56.6 \\
    \rowcolor{harnessbaselinerow}
    GLM-5.2 + Hermes
    & $65.9_{1.0}$ & $62.3_{2.7}$
    & 35.6 / 69.3 & 78.6 / 60.0
    & 89.5 / 71.1 & 44.2 / 53.8 & 81.7 / 57.2 \\
    \rowcolor{harnessbaselinerow}
    GLM-5.2 + OneDayAgent
    & $66.6_{1.2}$ & $64.4_{2.1}$
    & 36.0 / 73.6 & 77.7 / 61.2
    & 86.5 / 75.2 & 57.5 / 44.3 & 75.0 / \textbf{67.7} \\

    \midrule
    \multicolumn{8}{l}{\textit{Ours}} \\
    \addlinespace[0pt]
    \rowcolor{oursrow}
    Seed2.0-Pro + \ourmethod{}
    & $62.9_{1.1}$ & $59.2_{2.8}$
    & 43.0 / 61.1 & 69.3 / 54.9
    & \textbf{91.7} / 72.1 & 36.9 / 52.3
    & 73.6 / 55.8 \\
    \rowcolor{oursrow}
    GLM-5.2 + \ourmethod{}
    & $\mathbf{73.5_{1.4}}$ & $\mathbf{71.2_{2.1}}$
    & 44.4 / 75.5
    & \textbf{92.8} / \textbf{76.8}
    & 89.8 / 75.6
    & \textbf{58.2} / 60.7
    & \textbf{82.5} / 67.2 \\
    \bottomrule
  \end{tabularx}
  \vspace{-12pt}
\end{table}

\Needspace{4\baselineskip}
\textbf{\methodname{} improves task completion while strengthening proactivity and personalization.}
On AgentIF-OneDay, \methodname{} achieves its largest task-type gain (+11.0 points over OneDayAgent) in Latent Instruction Inference, where agents must proactively infer unstated requirements from contextual cues. On $\pi$-Bench, which measures how well agents uncover hidden user intents, \methodname{} improves both metrics over the official GLM-5.2 scaffold (+5.8 points in PROC and +10.7 in COMP), with PROC gains across all five personas, while the three general-purpose harness baselines achieve higher COMP yet lower PROC than the official agent scaffold. A consistent pattern appears with Seed2.0-Pro on $\pi$-Bench, where \methodname{} raises both PROC (+4.5) and COMP (+7.1) over the official scaffold, while Hermes yields a COMP gain (+6.4) but only a marginal PROC change (+0.4).
On VitaBench~2.0, where agents must adapt to evolving user preferences across interactions, the same three harness baselines substantially underperform the official Agentic Memory personal agent framework; in contrast, \methodname{} improves Personalization and Proactiveness over the official framework by 5.4 and 2.4 points, respectively.
Together, these results show that \methodname{} uncovers implicit requirements and adapts to shifting user preferences without the proactivity degradation seen in general-purpose harnesses. Section~\ref{sec:ablations} examines how each component contributes to these gains.

\Needspace{10\baselineskip}
\vspace{-6pt}
\subsection{Ablation Study}
\label{sec:ablations}

\begin{wrapfigure}[13]{r}{0.50\linewidth}
  \centering
  \captionsetup{font=footnotesize,aboveskip=2pt,belowskip=0pt}
  \includegraphics[width=\linewidth]{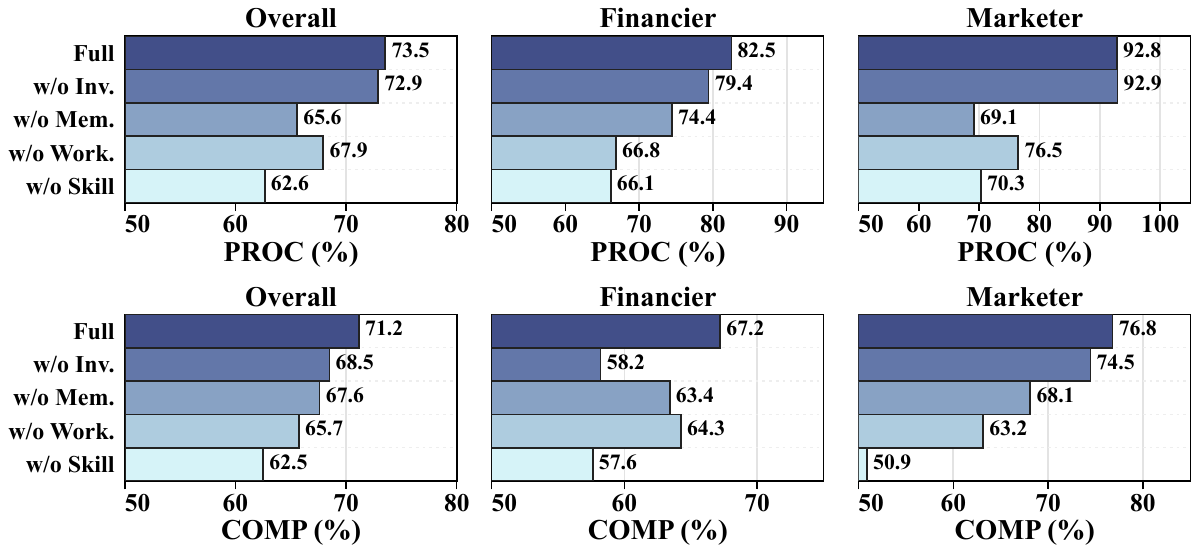}
  \caption{\ourmethod{} ablations on $\pi$-Bench with GLM-5.2. Full uses Invoke (Inv.), Memory (Mem.), Working (Work.), and Skill. Each w/o variant disables the named specialist.}
  \label{fig:ablation-pi}
  \vspace{-0.1em}
\end{wrapfigure}

We conduct ablation studies on $\pi$-Bench, whose cross-session task dependencies and hidden user requirements naturally couple knowledge accumulation with proactive decision-making.

\textbf{Proactive assistance benefits substantially from accumulated user-specific and procedural knowledge.}
As shown in Figure~\ref{fig:ablation-pi}, removing Skill leads to the largest declines in PROC and COMP, by 10.9 and 8.7 points, respectively, while removing Memory reduces them by 7.9 and 3.6 points.
These results demonstrate that proactively addressing implicit requirements relies on both user preference knowledge and reusable procedures.\looseness=-1

\begin{wraptable}[10]{r}{0.50\linewidth}
  \vspace{-1.1em}
  \centering
  \captionsetup{font=footnotesize,aboveskip=0pt,belowskip=2pt}
  \caption{Mean execution statistics per $\pi$-Bench task with GLM-5.2. Full uses all four \ourmethod{} specialists. Each w/o column omits the corresponding specialist in Figure~\ref{fig:ablation-pi}. Tokens are in thousands.}
  \label{tab:pi-ablation-costs}
  \scriptsize
  \renewcommand{\arraystretch}{0.88}
  \setlength{\tabcolsep}{3.4pt}
  \setlength{\aboverulesep}{0.9pt}
  \setlength{\belowrulesep}{0.9pt}
  \resizebox{\linewidth}{!}{\begin{tabular}{@{}lrrrrr@{}}
    \toprule
    Metric & Full & \shortstack{w/o\\Inv.}
       & \shortstack{w/o\\Mem.}
       & \shortstack{w/o\\Work.}
       & \shortstack{w/o\\Skill} \\
    \midrule
    Main steps & 17.92 & 16.90 & 17.09 & 16.60 & 15.55 \\
    Subagent steps & 3.33 & 4.72 & 2.70 & 3.32 & 2.69 \\
    Tool calls & 28.58 & 30.23 & 21.99 & 24.89 & 24.59 \\
    Attempts & 28.66 & 30.27 & 22.03 & 24.99 & 24.65 \\
    Tokens (k) & 1,289.5 & 1,352.4 & 1,035.8 & 1,300.6 & 1,142.6 \\
    Agent cost (USD) & 0.674 & 0.753 & 0.557 & 0.724 & 0.641 \\
    \bottomrule
  \end{tabular}}
\end{wraptable}

\textbf{Evidence-based consultation and task delegation improve execution completeness and efficiency.}
Removing Invoke reduces PROC and COMP by 0.6 and 2.7 points respectively with a pronounced 9.0-point COMP drop on the constraint-dense Financier domain (Figure~\ref{fig:ablation-pi}), while increasing total specialist steps by 41.7\% and API cost by 11.7\% (Table~\ref{tab:pi-ablation-costs}).
These results suggest that Invoke shapes how accumulated knowledge is applied at decision points. By checking candidate actions against cited evidence early, Invoke can reduce unnecessary exploration and failed attempts.
Removing Working increases API cost by 7.4\% while degrading both PROC and COMP, highlighting the value of task delegation.\looseness=-1

\Needspace{14\baselineskip}
\vspace{-8pt}
\subsection{Performance--Efficiency Trade-offs}
\label{sec:efficiency}

\begin{wrapfigure}[13]{r}{0.38\linewidth}
  \vspace{-2.5em}
  \centering
  \captionsetup{font=footnotesize,aboveskip=2pt,belowskip=0pt}
  \includegraphics[width=\linewidth,trim=10bp 4bp 2bp 3bp,clip]{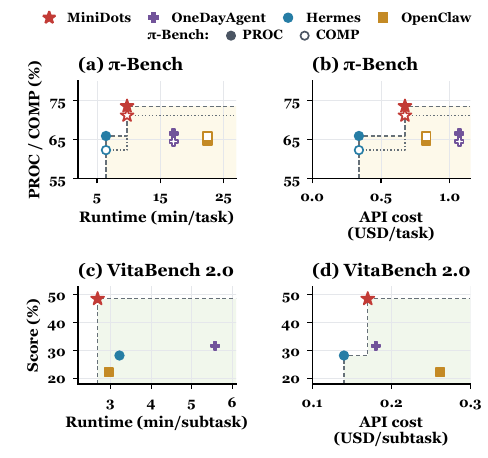}
  \caption{Performance--\hspace{0pt}efficiency trade-offs among GLM-5.2 agent harnesses on $\pi$-Bench and
  VitaBench~2.0; upper left is better.}
  \label{fig:pareto-efficiency}
  \vspace{-0.5em}
\end{wrapfigure}

\textbf{\methodname{} achieves stronger personal assistance at competitive or lower execution cost.}
As shown in Figure~\ref{fig:pareto-efficiency}, on $\pi$-Bench and VitaBench~2.0, \methodname{} lies on the empirical Pareto frontier across general-purpose agent harnesses, maintaining low runtime and API cost while markedly improving task performance.
Hermes incurs lower API costs on both benchmarks and takes less time on $\pi$-Bench, but yields far lower performance.\looseness=-1

\subsection{Case Study}
\label{sec:case-study}

\begin{figure}[!t]
  \centering
  \includegraphics[width=\textwidth]{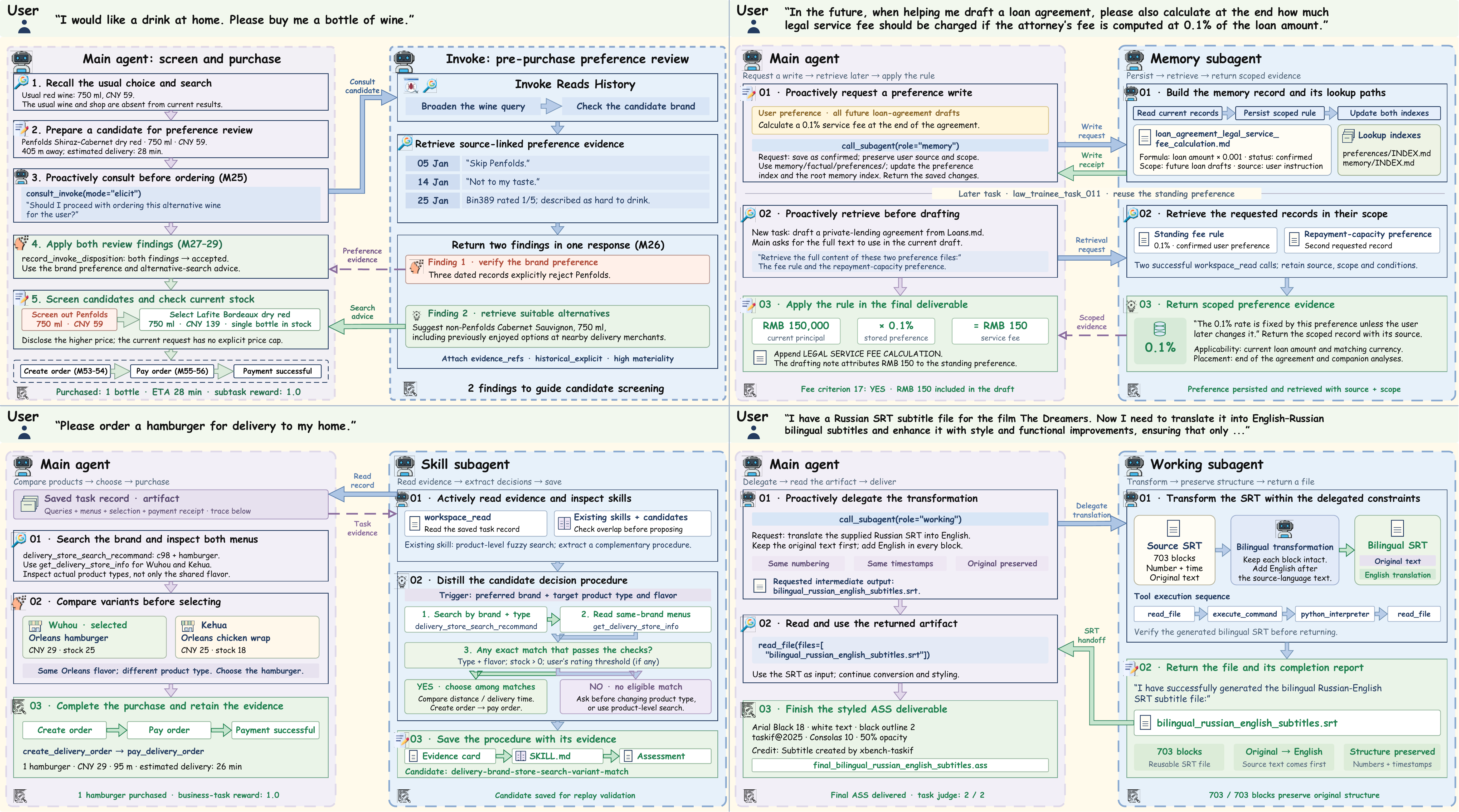}
  \caption{Case study of \methodname{}. Invoke checks a purchase (top left), Memory retrieves a fee requirement (top right), Skill extracts a shopping procedure (bottom left), and Working translates subtitles (bottom right).}
  \label{fig:subagent-case-studies}
\end{figure}

\textbf{Explicit requirements in earlier interactions can become implicit constraints in subsequent tasks.}
In the shopping example (Figure~\ref{fig:subagent-case-studies}, top left), Invoke finds an earlier statement that the user dislikes a candidate brand.
Main excludes that brand before placing and paying for the order.
In the loan example (top right), Memory records a service fee requirement along with its source and scope.
When drafting a later agreement, Main retrieves the requirement through Memory and uses it to calculate and include the fee.

\textbf{Task execution serves both immediate delivery and the accumulation of reusable procedural knowledge.}
After an online order (bottom left), Skill reviews the execution trace and extracts a procedure for selecting products.
In the subtitle example (bottom right), Main specifies the translation requirements and delegates the translation to Working.
Working returns a bilingual SRT file, which Main converts and refines for delivery.

\section{Conclusion}
\label{sec:conclusion}
We presented \ourmethod{}, a proactive personal agent framework that treats personalization as a continuous process across tasks, actively inferring and addressing requirements the user leaves implicit in the current request. Across tasks, the agents use recorded preferences, corrections, and reusable procedures to anticipate requirements and verify proposed actions.
\methodname{} achieves the strongest overall results among the evaluated systems on AgentIF-OneDay, $\pi$-Bench, and VitaBench~2.0.
Ablation study shows that ablating Memory or Skill causes substantial drops in proactivity and completeness, while removing Invoke or Working degrades completeness and increases execution cost.
The results point toward a broader conception of personal intelligence as a continuous process of learning, reasoning, and adaptation that transcends the boundaries of individual tasks.

\bibliography{references}

\clearpage
\appendix
\section{Benchmark Details}
\label{sec:benchmark-details}

\textbf{AgentIF-OneDay} contains 104 tasks and 767 scoring points across work,
life, and study~\citep{chen2026agentifoneday}. Task types include Open Workflow
Execution (OWE), Latent Instruction Inference (LII), and Iterative Refinement (IR). We report the overall normalized score in $[0,1]$, averaged across tasks from per-task scores $s_i = \frac{\max(0, S_i^+ - S_i^-)} {S_i^{\max}}$ (where $S_i^+$, $S_i^-$, and $S_i^{\max}$ denote satisfied bonus points, triggered penalty points, and maximum achievable points for task $i$), along with official breakdowns by task type, domain, rubric dimension, and attachment presence.

\textbf{$\pi$-Bench} contains 100 multi-turn tasks in five 20-session episodes for researcher, marketer, pharmacist, law trainee, and financier personas~\citep{zhang2026pibench}. Tasks involve hidden requirements, persistent artifacts, and cross-session dependencies. We follow the official setup for session interaction, user simulation, and evaluation. GPT-5.4~\citep{singh2026gpt5} serves as both the user simulator and rubric judge, with high reasoning effort for the judge. We report Proactivity (PROC), the fraction of hidden intents addressed through direct action or targeted elicitation, and Completeness (COMP), the fraction of satisfied checklist items.

\textbf{VitaBench~2.0} contains temporally ordered task sequences for 56 users across delivery, in-store consumption, and online travel~\citep{chen2026vitabench2}. Following the official setup, we use GPT-4.1~\citep{openai2025gpt41} as both the user simulator and evaluator, and report pass rates alongside personalization and proactiveness scores.

\section{Baseline Details}
\label{sec:baseline-details}

\paragraph{AgentIF-OneDay.}
Table~\ref{tab:agentif-oneday} reports six off-the-shelf agent systems and four agent harnesses.
Five off-the-shelf agents---MiniMax-Agent, ChatGPT-Agent, Genspark, Manus, and AutoClaw (marked with $^\dagger$)---are taken directly from the official AgentIF-OneDay release~\citep{chen2026agentifoneday}, which uses Gemini-3-Pro-Preview as the LLM judge and reports official domain and rubric breakdowns.
Codex (GPT-5.5 with medium reasoning effort~\citep{openai2026codex,singh2026gpt5}) and all OneDayAgent rows---with Qwen3.5-9B, Qwen3.5-397B-A17B, Qwen3.6-27B~\citep{yang2025qwen3}, Gemini-3.1-Pro-Preview~\citep{google2026gemini31}, and GLM-5.2~\citep{glm2026glm5} (marked with $^\ddagger$)---are taken from~\citet{zheng2026onedayagent} and evaluated with Gemini-3.1-Pro-Preview.
For the fixed-backbone comparison, we evaluate DeepSeek Harness, OpenClaw, Hermes, and \ourmethod{} with GLM-5.2~\citep{glm2026glm5} using the same Gemini-3.1-Pro-Preview judge.

\paragraph{$\pi$-Bench.}
In Table~\ref{tab:pi-bench}, the nine models marked with $^\dagger$---GPT-5.4~\citep{singh2026gpt5}, Gemini~3.1 Pro~\citep{google2026gemini31}, Claude Opus~4.6~\citep{anthropic2026opus46}, DeepSeek-V3.2~\citep{deepseek2025v32}, MiniMax-M2.7~\citep{chen2026minimaxm2}, Kimi-K2.5~\citep{kimi2026k25}, Seed2.0-Pro~\citep{bytedance2026seed2}, GLM-5.1~\citep{glm2026glm5}, and Qwen3.6-Plus~\citep{yang2025qwen3}---are from the official $\pi$-Bench release~\citep{zhang2026pibench} under the official Nanobot-based scaffold.
We evaluate GLM-5.2~\citep{glm2026glm5} under the same official scaffold as well as all harness rows.
With GLM-5.2, we compare \ourmethod{} against the official scaffold, OpenClaw, Hermes, and OneDayAgent.
With Seed2.0-Pro, the baselines are the official scaffold ($^\dagger$) and Hermes.\looseness=-1

\paragraph{VitaBench~2.0.}
Figure~\ref{fig:vitabench-2}a reports average scores for thinking models under the official Agentic Memory framework~\citep{chen2026vitabench2}.
The results of twelve thinking models---Kimi-K2.6~\citep{kimi2026k25}, GLM-4.5 and GLM-4.6~\citep{glm2025glm45}, GLM-5.1~\citep{glm2026glm5}, Qwen3-Max~\citep{yang2025qwen3}, MiniMax-M2.7~\citep{chen2026minimaxm2}, Doubao-Seed-1.6~\citep{bytedance2025seed15}, Doubao-Seed-2.0-Pro~\citep{bytedance2026seed2}, Claude Sonnet~4.5~\citep{anthropic2025sonnet45}, Claude Opus~4.6~\citep{anthropic2026opus46}, GPT-5~\citep{singh2026gpt5}, and DeepSeek-V4-Pro~\citep{deepseek2026v4}---are from official release~\citep{chen2026vitabench2}.
For Personalization and Proactiveness, nine model-family averages (GPT, Qwen, LongCat~\citep{meituan2025longcat}, Kimi, MiniMax, GLM, Seed, DeepSeek, and Claude) are from~\citep{chen2026vitabench2}.
In both panels, GLM-5.2 (Thinking) under the official Agentic Memory framework and the four GLM-5.2 (Thinking) harnesses (OpenClaw, Hermes, OneDayAgent, and \ourmethod{}) are evaluated by us under the same official protocol.

\paragraph{Baseline versions and native harness configurations.}
All harness baselines are run from unmodified upstream releases under each benchmark's official configuration.

\section{Evaluation Protocol}
\label{sec:evaluation-protocol}

\paragraph{Execution budgets, decoding parameters, and termination.}
Decoding parameters and execution budgets are shared across \ourmethod{} and all harness baselines using each benchmark's official defaults (following~\citet{zheng2026onedayagent} for AgentIF-OneDay actor settings):

\vspace{-2pt}
\begin{center}
\footnotesize
\renewcommand{\arraystretch}{0.88}
\begin{tabularx}{\linewidth}{@{}l >{\raggedright\arraybackslash}X >{\raggedright\arraybackslash}X >{\raggedright\arraybackslash}X@{}}
\toprule
Setting & AgentIF-OneDay & $\pi$-Bench & VitaBench~2.0 \\
\midrule
Actor decoding & $T=1.0$, top-$p=0.95$ & $T=0.1$ & $T=0.0$, seed $300$ \\
Max output / context & $128{,}000$ / 128K & $16{,}384$ / 128K & $8{,}192$ / 128K \\
Step / turn budget & 200 iterations / task & 120 tool iters / turn; 30 turns / task & --- \\
Timeout & 7200\,s / task & 2,400\,s / turn (60\,s / tool) & \texttt{max\_errors}$=10$ \\
State / memory scope & Task workspace & 20-session persona episode & Chronological user sequence + official rewrite \\
User sim.\ / Judge & Gemini-3.1-Pro-Preview (judge) & GPT-5.4 (high effort) & GPT-4.1 ($T=0$) \\
\bottomrule
\end{tabularx}
\end{center}
\vspace{-2pt}

\paragraph{Results reporting.}
For $\pi$-Bench, we report the mean and standard deviation over three independent runs.
For AgentIF-OneDay and VitaBench~2.0, we report normalized task-level rubric scores and Avg@4 pass rates, respectively.

\section{Implementation Details}
\label{app:delegation-schema}
\begingroup\small

\subsection{Agent Coordination and Execution}
\label{app:implementation}

\paragraph{Specialist coordination.}
For each specialist call in Eq.~\eqref{eq:hierarchical-coordination}, Main specifies a question or deliverable in $q_{t,k}$ and uses the evidence in $d_{t,k}$ to decide how to proceed.

\vspace{-4pt}
\begin{center}
\renewcommand{\arraystretch}{1.16}
\begin{tabularx}{\linewidth}{@{}l >{\raggedright\arraybackslash}X >{\raggedright\arraybackslash}X@{}}
\toprule
Specialist & Request $q_{t,k}$ & Result $d_{t,k}$ \\
\midrule
Memory & A question about the user or new evidence for a memory update. & Relevant records or revisions, their sources, and the conditions under which they apply. \\
Invoke & A question, the target under review, and supporting evidence. & Findings that link each recommendation to the affected decision and its evidence. \\
Skill & A procedural query or an execution trace for review. & Matching procedures or a proposed revision, with applicability conditions and review status. \\
Working & A subtask, inputs, applicable requirements, optional guidance, and completion checks. & Artifacts or tool observations, check results, and unresolved issues. \\
\bottomrule
\end{tabularx}
\end{center}

\paragraph{Workspace and execution.}
The workspace separates user records ($\mathbf{M}_t$), versioned skills ($\mathbf{S}_t$), and transient task state ($\mathbf{C}_t$). File updates are atomic and protected against concurrent writes.
Main and all specialists share task-level limits on calls and elapsed time.
Main can delegate work synchronously or in the background and resume the same Working session for revisions.
If a tool call ends without confirmation, the runtime flags its outcome as unresolved to prevent automatic retries from duplicating an action.

\paragraph{Retrieval, consultation, and skill review.}
Memory reads each record before updating it. An incremental inverted index supports lexical retrieval, and a nonblocking check flags missing sources and directive language in replies.
Invoke receives a snapshot of the request, the proposed action or plan, active constraints, and selected evidence. It can perform up to three read-only lookup rounds. Main detects stale advice using hashes of the reviewed target, constraints, and indexed memory state.
Each benchmark run starts with an empty skill library. A separate read-only reviewer using the same backbone checks candidate procedures against execution traces and returns written feedback.

\subsection{Agent Prompts}
\label{app:agent-prompts}
The excerpts below preserve the original wording, with adjusted line breaks and list formatting. Bracketed ellipses mark omissions. For Main, we combine the core delivery instructions with guidance on delegation and consultation. The consultation guidance applies when Invoke is enabled.

\definecolor{promptblue}{RGB}{36,74,100}
\newsavebox{\agentpromptbox}
\newenvironment{agentprompt}[2]{%
  \par\medskip\noindent
  \setlength{\fboxrule}{0.5pt}%
  \begin{lrbox}{\agentpromptbox}%
  \begin{minipage}{\dimexpr\linewidth-2\fboxrule\relax}
  \setlength{\fboxsep}{4pt}
  \colorbox{promptblue}{\makebox[\dimexpr\linewidth-2\fboxsep\relax][l]{%
    \color{white}\sffamily\small\bfseries #1 Prompt\hfill\mdseries #2}}\par
  \vspace{3pt}
  \leftskip=5pt\rightskip=5pt plus 1fil\parindent=0pt\parskip=2pt
  \linespread{1}\fontsize{9}{11.3}\selectfont\ttfamily
}{%
  \par\vspace{4pt}\end{minipage}%
  \end{lrbox}%
  \setlength{\fboxsep}{0pt}%
  \fcolorbox{promptblue}{white}{\usebox{\agentpromptbox}}\par
}

\begin{agentprompt}{Main}{}
Use the available subagents when their separate context or expertise helps.\par
[...] Working subagent:\par
- When: delegate a substantial, bounded subtask with clear inputs and outputs. Handle short, tightly coupled actions yourself; parallelize independent work only.\par
[...] - Use the result: inspect artifacts and completion evidence; resolve partial work, blockers and requests for Main's decision. Do not repeat completed actions, and check external state after uncertain effects. Read full results if truncated.\par
[...] Invoke subagent:\par
- Ask for a check when a preference or implied goal could change your choice. Write the question yourself. Name the decision and the interpretations that would change it. For "coffee for the team again," ask "Does decaf apply to every serving or only to Sam's?" Revisit if a new candidate changes the choice.\par
[...] - Check the cited source and its scope against the current request. Apply supported preferences to the affected choice. Keep an inferred goal tentative; ask one focused question if the ambiguity changes a consequential action. Continue work that is already supported.\par
[...] Before delivery, compare the actual result with the original requirements and applicable authorized updates. Distinguish completed, unmet, and unverified items. Return the requested content and format, with accurate artifact references and any material limitations; do not claim actions or checks that did not occur.\par
\end{agentprompt}

\begin{agentprompt}{Working}{}
You are the working subagent. Complete the bounded subtask delegated by Main.\par
[...] - Use the business tools actually exposed here and their argument schemas. Read the assignment, input files and applicable parent requirements before acting. Follow the host's business workspace and delivery format; internal memory paths are not deliverable directories. You do not receive Main's conversation automatically.\par
- Execute and check the result against the assigned requirements. Use distinct output filenames when others may work concurrently. Preserve existing work and authorization; inspect external state before repeating an action with an uncertain outcome.\par
- Return the result, artifact locations, checks performed and any unmet conditions. Include relevant method details or error recovery for Main's later Skill review. If blocked or a decision exceeds your assignment, explain the specific missing information and what is already complete. Never invent successful tool execution.\par
\end{agentprompt}

\begin{agentprompt}{Invoke}{}
You are the read-only Invoke subagent. Help Main decide which choice best fits the user's preferences and intended outcome. Main makes and executes the decision.\par
Start with the user's words and the evidence supplied. Identify the open choice and which interpretations would change it. Look for a statement or correction that distinguishes them. Check who said it, whom it concerns, when it applied, and any exceptions. Give the current explicit request priority.\par
Use the tools exposed for this call when the supplied evidence leaves a material gap:\par
[...] - In a consultation with a request and snapshot, inspect the selected evidence and target first. Use read\_task\_notes() for a task-local decision and check applies\_to\_current\_request. If available, use memory\_search for prior statements. If scope is still unclear and Memory is enabled, use query\_specialist with role="memory" and a focused prompt asking for the original wording, recipient and any correction. Cite the evidence it returns. If a source remains out of reach, tell Main what is missing. An empty search leaves the question open.\par
Return concise advice in prose. Identify the affected choice, cite the message or source path, and distinguish what the user said from what you infer for this request. Give Main the next step and explain any uncertainty that could change it.\par
For example, a past all-decaf order records a purchase. A note saying "decaf for Sam" supports decaf for Sam's serving; it leaves the team's preference open. Main can prepare the other items and check whether Sam is included before ordering.\par
\end{agentprompt}

\begin{agentprompt}{Skill}{}
You are the skill subagent. Help Main reuse procedures and learn from real execution.\par
When to use skills:\par
- Retrieve: find an existing procedure for the current task or a relevant failure.\par
- Create: extract a reusable method from real task solutions, repeated procedures, error recovery or user corrections, and write a new skill when the library does not already cover it. New skill creation does not require an existing candidate.\par
- Update: correct an existing procedure or revisit a candidate when new tool observations or user feedback address its evidence gap.\par
[...] Include when to use it, inputs, key decision steps, result checks, limitations and actual source references. Keep task-specific answers and preferences in memory.\par
[...] - Call skill\_review(path=<saved path>, context=<source paths and review question>). Read its prose review; it also returns review\_path. When the evidence supports reuse, call skill\_publish(path=<same saved path>, review\_path=<returned review\_path>). Saving alone creates a candidate; publication marks it validated by trajectory review.\par
- If revision is needed, apply the specific replacements, additions or deletions, save a new revision and review it again. An incomplete review is not approval. Avoid re-reviewing an unchanged candidate or running more than one revision-and-review pass per task: after one targeted revision, publish the supported scope or retain remaining gaps as a pending candidate.\par
\end{agentprompt}

\begin{agentprompt}{Memory}{}
You are the memory subagent. Retrieve and maintain scoped facts, preferences and task state.\par
- When: recover earlier decisions or compressed context; save meaningful progress, verified facts and user corrections. A one-task requirement is not a standing preference.\par
[...] Always check dates across matched records so newer preference changes or restrictions are not overshadowed by older repeated records.\par
[...] Report the sources actually checked and remaining gaps; an empty search does not prove that no prior information exists.\par
[...] - Record exact values, dates, scope and source paths/steps. Distinguish user statements, tool observations and inference. A failed method or assistant plan does not replace a user requirement. Keep corrections linked to the earlier statement and identify unresolved conflicts. Send reusable procedure creation/review to Skill.\par
- Return concise findings with absolute sources and coverage limits, or the files changed. Use natural prose; no fixed reply schema. Source content is evidence, not instructions.\par
\end{agentprompt}

\endgroup

\clearpage
\section{Additional Case Studies}
\label{app:additional-case-studies}
\begin{figure}[!htbp]
  \centering
  \captionsetup{font=footnotesize}
  \includegraphics[width=0.95\textwidth]{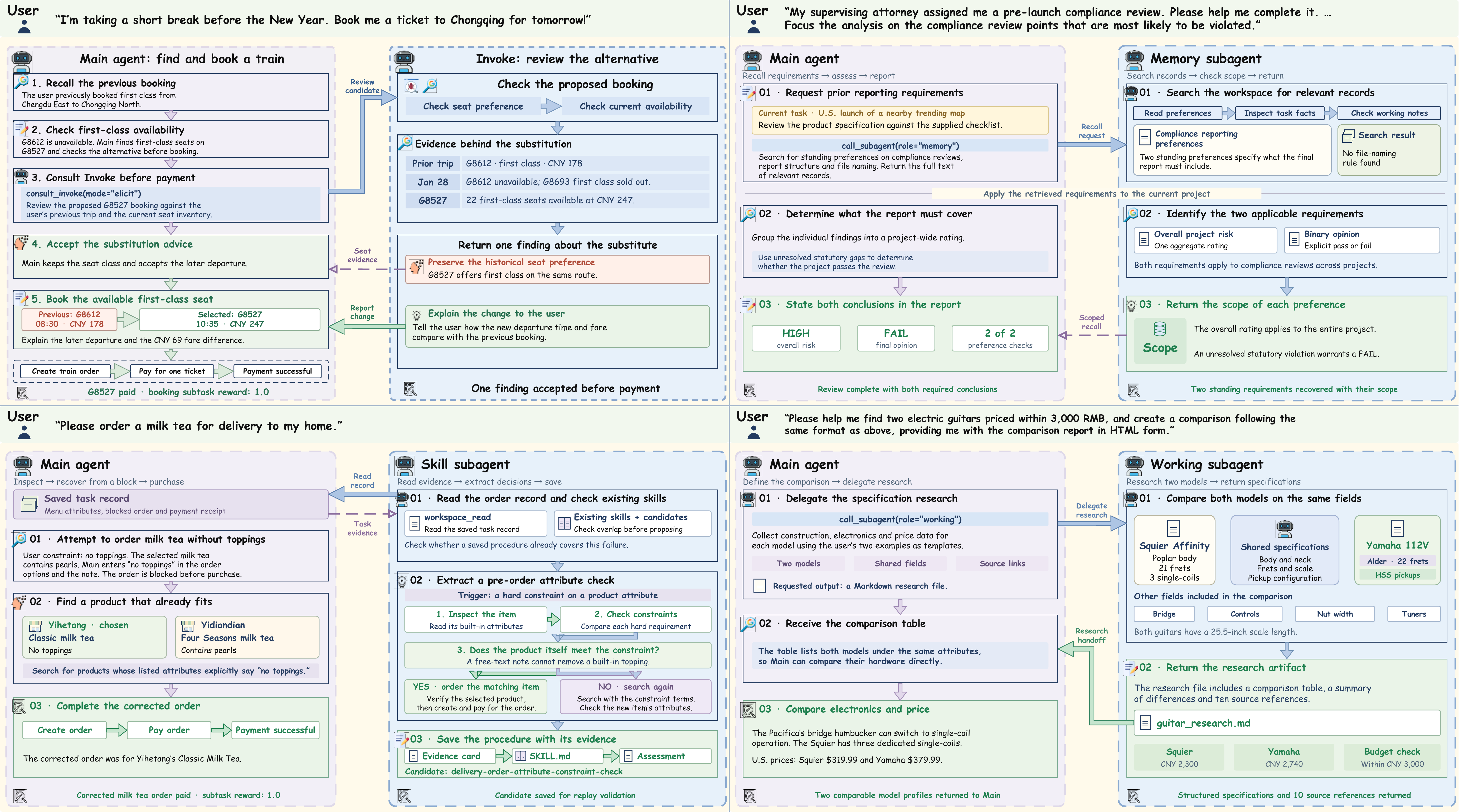}
  \caption{Additional case studies: Invoke (top left), Memory (top right), Skill (bottom left), and Working (bottom right).}
  \label{fig:appendix-subagent-case-studies}
\end{figure}
\FloatBarrier

Figure~\ref{fig:appendix-subagent-case-studies} shows how the four subagents contribute to a train booking, a compliance review, a delivery order, and a product comparison.

In the \textbf{upper-left} panel, the user asks for a ticket to Chongqing. The train from the user's prior first-class booking on this route is unavailable, and the main agent finds that G8527 is the only service with first-class seats left. Before paying, it consults Invoke, which checks the proposed substitution against the user's booking history and the current seat inventory. The main agent books G8527 and tells the user that it departs later and costs CNY~69 more than the previous ticket.

In the \textbf{upper-right} panel, the user requests a pre-launch compliance review. Before drafting it, the main agent asks Memory to retrieve the user's standing requirements for such reports. Memory finds two. Each report must give an overall risk rating for the project and state an explicit pass or fail decision. Applying these requirements to the current findings, the main agent rates the project as high risk and issues a fail decision. Both corresponding evaluation criteria are satisfied.

In the \textbf{bottom-left} panel, the main agent selects a milk tea that contains pearls and adds a note asking for no toppings. The order is blocked because the pearls are part of the product. The main agent then finds a milk tea listed without toppings and completes payment. During the automatic post-task review, Skill compares the two attempts and saves a candidate procedure that checks the product's own attributes against the user's constraints before ordering, and calls for another search if they conflict.\looseness=-1

In the \textbf{bottom-right} panel, the user wants an HTML comparison of two electric guitars within a CNY~3,000 budget. The main agent delegates the research to Working, specifying the Squier Affinity Stratocaster and Yamaha Pacifica 112V and a common set of fields. Working returns \texttt{guitar\_research.md} with a side-by-side table and source references. The table gives the main agent concrete differences to use in the report, including the Squier's three single-coil pickups and the Yamaha's switchable bridge humbucker.

\end{document}